\documentclass[twoside]{article}
\usepackage{PRIMEarxiv}
\usepackage[title,titletoc]{appendix}
\usepackage[utf8]{inputenc} 
\usepackage[T1]{fontenc}    
\usepackage{hyperref}       
\usepackage{url}            
\usepackage{booktabs}       
\usepackage{amsfonts}       
\usepackage{nicefrac}       
\usepackage{microtype}      
\usepackage{lipsum}
\usepackage{fancyhdr}       
\usepackage{graphicx}       
\usepackage{algorithm}      
\usepackage{algpseudocode}
\usepackage{xcolor}         
\usepackage{subcaption}
\usepackage{makecell}
\usepackage{tikz}
\usetikzlibrary{positioning,arrows.meta,calc}
\usepackage{amsmath}        
\usepackage{array}          
\usepackage{float}
\graphicspath{{media/}}     

\usepackage[dvipsnames]{xcolor}
\definecolor{OutputGreen}{HTML}{2E7D32}
\definecolor{bordergray}{RGB}{180,180,180}

\title{Agentic visual retrieval-augmented generation for evidence-grounded land-use characterization
}

\author{
  Evania Cheng \\
  Lawrence Berkeley National Laboratory \\
  Georgia Institute of Technology \\
  Berkeley, CA \\
  \texttt{echeng2@lbl.gov, echeng76@gatech.edu} \\
  \And
  Daniela Ushizima \\
  Lawrence Berkeley National Laboratory \\
  University of California, San Francisco \\
  University of California, Berkeley \\
  Berkeley, CA \\
  \texttt{DUshizima@lbl.gov, Danivision@berkeley.edu}
}

\begin{document}
\maketitle

\begin{abstract}
Vision-language models (VLMs) have demonstrated strong performance in the interpretation of satellite and remote sensing imagery for tasks such as land-use classification, infrastructure identification, and environmental monitoring. However, these models remain prone to making plausible but unsupported claims. These hallucinations are especially problematic in geospatial analysis, where unsupported interpretations can affect environmental monitoring, urban planning, disaster response, and resource management. To increase model reliability, Visual Retrieval-Augmented Generation (Visual RAG) enables quick recovery of relevant images that strengthen visual grounding, ensuring that generated claims are backed by actual visual evidence. However, the retrieval is typically performed once and lacks further verification of whether the retrieved evidence actually supports the generated claims. To address these limitations, we propose an Agentic Visual RAG software that retrieves similar reference images, conditions a VLM's geospatial interpretation on the class labels of those neighbors, and verifies the remaining claims against the query image and the retrieved evidence in an iterative loop before returning the final answer. Rather than relying on a single retrieval step, the system performs a verify-and-revise loop for claim validation to identify insufficient or contradictory statements and provides additional evidence when uncertainty remains. This iterative evidence-driven workflow is more closely aligned with the way geospatial analysts compare reference imagery; it evaluates alternative interpretations, and revises conclusions as additional evidence becomes available. We evaluate our framework on the UC Merced Land Use Dataset, considering four vision-language backbones (LLaVA-v1.6-Mistral-7B, Qwen3-VL-2B, Qwen3-VL-8B, Qwen3-VL-8B-Thinking). We compare our Agentic Visual RAG with direct VLM inference and an agentic ablation without image retrieval, using task accuracy, hallucination ratio, and retrieval effectiveness. This work contributes to developing reliable, transparent, and evidence-grounded AI systems for both geospatial characterization and broader scientific image analysis.
\end{abstract}

\section{Introduction}
Geospatial characterization relies on satellite, aerial, and remote sensing imagery~\cite{jensen2015intro} to identify and describe land cover, land use, infrastructure, environmental conditions, and changes across the Earth's surface. These analyses support applications ranging from disaster response and environmental monitoring to urban planning and precision agriculture. As remote sensing datasets continue to grow, manual interpretation has become increasingly time-consuming and requires substantial domain expertise~\cite{zhu2017deep, ma2019deep}.

Recent progress in multimodal artificial intelligence has enabled Vision Language Models (VLMs), such as LLaVA~\cite{liu2023visual} or Qwen~\cite{bai2023qwen}, to perform image captioning, scene interpretation, and visual question answering directly from imagery. Geospatial VLMs~\cite{liu2024remoteclip,kuckreja2024geochat,liu2026skymoe} extend these capabilities to remote sensing data, enabling natural language interpretation of complex scenes. Despite these advances, VLMs remain susceptible to generating plausible but unsupported claims, commonly referred to as hallucinations, which limit their reliability in geospatial applications~\cite{liu2024surveyhallucination}. 

\begin{figure}[t]
\centering
\includegraphics[width=1.0\linewidth]{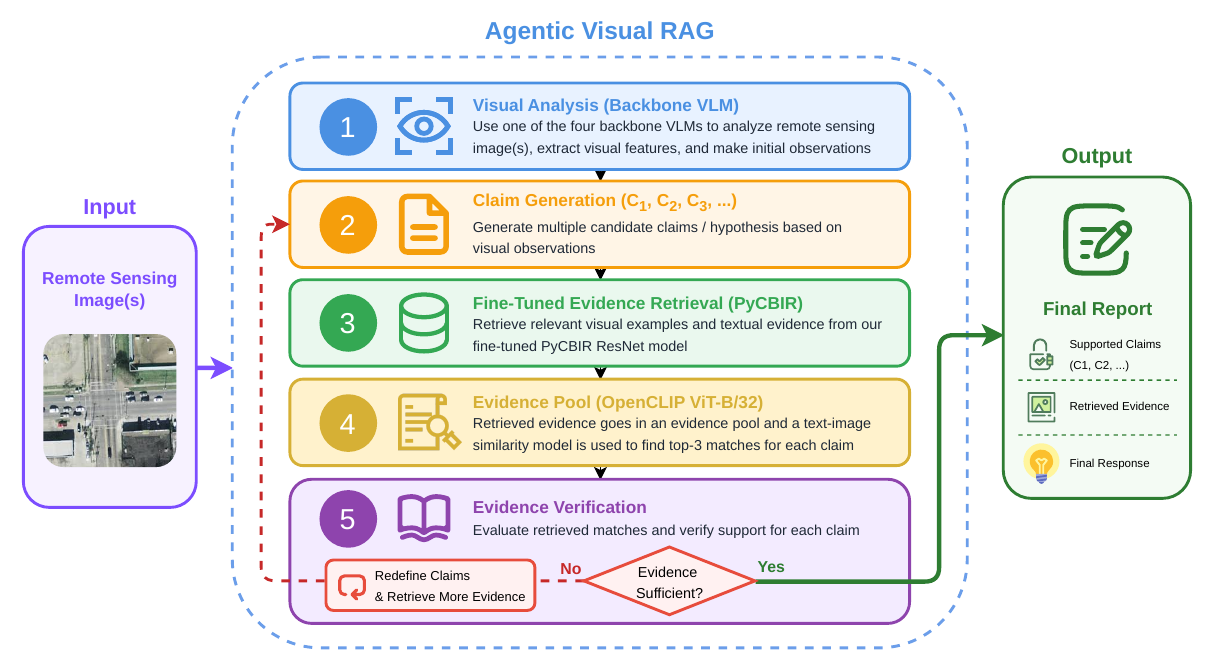}
\caption{Overview of the proposed Agentic Visual RAG framework. The workflow consists of Content-based image retrieval (CBIR) with a neighbor class vote, initial image interpretation, claim extraction, claim verification, and iterative refinement.}
\label{fig:framework}
\end{figure}

Retrieval-Augmented Generation (RAG) techniques can improve the reliability of generative models by incorporating context from external sources~\cite{lewis2020rag} during generation. Visual Retrieval-Augmented Generation (Visual RAG)~\cite{yu2025visrag} extends this paradigm by retrieving similar images and associated metadata to ground results on domain specific problems. Although Visual RAG can improve interpretability and reduce hallucinations, current retrieval-based approaches typically assume that a single-step retrieval is sufficient without explicitly verifying whether generated claims are supported. 

However, this assumption differs from how geospatial interpretation is typically performed. Human geospatial analysts rarely conclude from a single observation. Instead, they compare multiple reference images, evaluate competing interpretations, and revise their assessments as new evidence becomes available. This iterative evidence-based process is largely absent from current VLM and Visual RAG systems. 

To fill this gap, we propose an Agentic Visual RAG framework that updates initial image interpretation from retrieved visual evidence before finally answering. We use ``agentic'' to denote the reflection pattern, one of the four agentic design patterns introduced by Ng et al.~\cite{ng2024reflection}, together with tool use, planning, and multi-agent collaboration. Under reflection, the same LLM criticizes its own draft and rewrites it. Ng treats the pattern as agentic when the rewrite is repeated a fixed number of times and the order of steps is set in advance~\cite{ng2024planning}. Singh et al.~\cite{singh2024agentic} use this concept of ``agentic'' similarly; an LLM produces the critique and revises the draft before the answer is returned.

In our framework, this reflection pattern is applied to the model's working interpretation. The system retrieves a top-$k$ gallery neighborhood once before the first interpretation. Each cycle then decomposes the working interpretation into claims, ranks neighbors for each claim with OpenCLIP, and labels each claim as \texttt{supported}, \texttt{insufficient}, or \texttt{contradicted}. Additional neighbors are added only when insufficient claims remain. Supported claims are kept, contradicted claims are rewritten, and insufficient claims are rewritten after additional neighbors enter the pool. Fig.~\ref{fig:framework} shows this cycle from top to bottom, numbered according to the sequence of steps. The cycle repeats until every remaining claim is supported or the iteration limit $T_{\max}=5$ is reached, and the returned characterization consists of the set of claims that passed. This design aims to follow the way geospatial analysts compare reference imagery and revise their findings as further evidence becomes available.

The contributions of this work are summarized as follows:
\begin{itemize}
    \item Introduce an Agentic Visual RAG framework for geospatial characterization that incorporates iterative evidence retrieval, claim evaluation, and interpretation refinement.
    \item Develop a claim-level verification strategy to determine whether the geospatial claims generated are supported, insufficient, or contradicted by the query image and the retrieved evidence.
    \item Establish a multi-dimensional evaluation framework for AI-assisted geospatial image understanding using metrics including task accuracy, hallucination ratio, and retrieval effectiveness.
    \item Demonstrate that featurization with a fine-tuned CNN, combined with iterative claim verification, improve accuracy of image characterization for four VLM backbones, and that the ablation, which excludes the content-based image retrieval, remove those gains.
\end{itemize}

\section{Related Work}

\subsection{Vision-language models for remote sensing}
General-purpose instruction-tuned VLMs such as LLaVA~\cite{liu2023visual} and Qwen3-VL~\cite{bai2025qwen3} transfer imperfectly to overhead imagery. This has motivated domain-specific models, including contrastive encoders such as RemoteCLIP~\cite{liu2024remoteclip} and conversational models such as GeoChat~\cite{kuckreja2024geochat}, which reports $84.43\%$ accuracy on UC Merced. Training-free alternatives also exist: GeoVision Labeler~\cite{hacheme2025geovision} prompts general VLMs and LLMs for zero-shot classification and compares against a fine-tuned ResNet50 on UC Merced. Despite current efforts, hallucination remains a known weakness of large VLMs~\cite{liu2024surveyhallucination}. Instead of training a VLM for remote sensing, we focus on testing whether retrieved reference imagery and explicit verification make off-the-shelf backbones more reliable.

Content-based image retrieval (CBIR) has been a popular solution for searching large image collections by visual content rather than by manually assigned keywords or metadata~\cite{datta2008image}, with important applications to remote sensing archives~\cite{demir2016hashing}. More recently, retrieval has been coupled with generative models so that language and vision-language models can condition their answers on retrieved documents or images, reducing hallucination and improving factual accuracy. RS-RAG~\cite{wen2025rsrag} builds a multimodal knowledge vector database of remote sensing imagery and text, retrieves and re-ranks entries for image or text queries, and conditions a VLM on the result for captioning, classification, and Visual Question Answering (VQA). ImageRAG~\cite{zhang2024imagerag} applies retrieval to ultra high resolution imagery by selecting relevant image regions as visual context. In the general multimodal setting, VisRAG~\cite{yu2025visrag} retrieves document images directly, using retrieval as a single step that precedes generation. They do not test whether the generated statements are supported by the retrieved evidence, which is the gap our framework addresses.

\subsection{Agentic and self-correcting generation}
Retrieval-augmented generation~\cite{lewis2020rag} has been extended with loops that decide when to retrieve and how to react to retrieved content. Within the reflection pattern above, Self-Refine~\cite{madaan2023selfrefine} prompts an LLM to draft, criticize, and rewrite, and Self-RAG~\cite{asai2024selfrag} trains a model to critique its own passages and outputs. Corrective RAG~\cite{yan2024crag} evaluates retrieval quality and triggers further retrieval when it is poor. A survey of agentic RAG~\cite{singh2025agenticrag} treats reflection, tool use, and planning as separate patterns, and it presents a fixed critique-and-rewrite cycle, as in Self-Refine, as reflection. ReAct~\cite{yao2022react} belongs to tool use: the model interleaves reasoning with tool calls. In remote sensing, RS-Agent~\cite{xu2024rsagent} likewise lets an LLM select among specialized models and retrieve domain knowledge, and a recent survey~\cite{talemi2026agentic} organizes agentic systems for Earth observation by planning, retrieval, and memory design. CaVE-VLM-CoT~\cite{rao2026cave} uses a reflection-based agentic RAG pipeline to verify claims, with up to three retrieval attempts. Our framework follows the same reflection pattern, using reference images as the evidence base to verify claims within a fixed refinement cycle.

Decomposing long outputs into atomic claims for checking is established in text analysis. FActScore~\cite{min2023factscore} scores factual precision over atomic facts, and RAGChecker~\cite{ru2024ragchecker} gives claim-level diagnostics for RAG systems. MRAG-Suite~\cite{ji2025mragsuite} extends this to visual RAG with MM-RAGChecker, a claim-level judge that verifies answers against retrieved text and images. We use claim decomposition in two ways: as an inference-time filter that removes unsupported statements, and as the basis of our hallucination metric. Unlike benchmark-oriented judges, our verifier operates inside the generation loop on remote sensing scenes, and its labels are validated by human review.

Compared with prior remote sensing RAG~\cite{wen2025rsrag,zhang2024imagerag}, we add claim-level verification and iterative refinement in an end-to-end framework designed to be reproducible, and for local-first execution. Compared with reflection methods~\cite{asai2024selfrag,madaan2023selfrefine,rao2026cave} and tool-selecting agents~\cite{yao2022react,xu2024rsagent}, we run a verify-and-revise loop in fixed order and ground each label in overhead images retrieved by a domain-adapted CBIR backend. Compared with claim-level evaluators~\cite{ji2025mragsuite,min2023factscore,ru2024ragchecker}, we use the verdicts to revise the answer, not only to score it.

\section{Materials}

\subsection{UC Merced land use dataset}
\begin{figure}[t]
\centering
\includegraphics[width=0.85\linewidth]{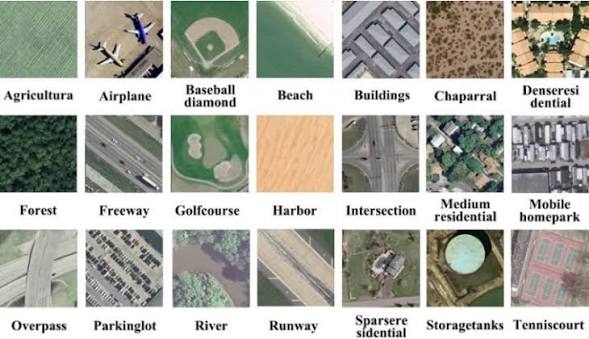}
\caption{Image classes according to the UC Merced Land Use Dataset.}
\label{fig:dataset}
\end{figure}

To validate the proposed framework, we rely on the UC Merced Land Use Dataset~\cite{yang2010bag}, a widely adopted benchmark for remote sensing scene classification and land-use characterization. Fig.~\ref{fig:dataset} shows one example image from each of these 21 classes. The dataset key specifications are summarized below:
\begin{itemize}
    \item Volume and Balance: 2,100 RGB aerial images evenly distributed across 21 classes (100 images per class).
    \item Dimensions and Resolution: $256 \times 256$ pixels per image at a spatial resolution of 0.3~m per pixel.
    \item Semantic Categories: \texttt{agricultural}, \texttt{airplane}, \texttt{baseball diamond}, \texttt{beach}, \texttt{buildings}, \texttt{chaparral}, \texttt{dense residential}, \texttt{forest}, \texttt{freeway}, \texttt{golf course}, \texttt{harbor}, \texttt{intersection}, \texttt{medium residential}, \texttt{mobile home park}, \texttt{overpass}, \texttt{parking lot}, \texttt{river}, \texttt{runway}, \texttt{sparse residential}, \texttt{storage tanks}, and \texttt{tennis court}.
\end{itemize}

\subsection{Vector database for image retrieval}

All images in the UC Merced Land Use Dataset were indexed using pyCBIR~\cite{araujo2016searchable,ARAUJO201913} to form the retrieval database used by the Agentic Visual RAG framework. pyCBIR is an open-source Python tool for content-based image retrieval developed at Lawrence Berkeley National Laboratory (CAMERA). Rather than relying on text keywords or manually assigned metadata, it performs reverse image search: given a query image, it ranks visually similar samples from a reference collection. pyCBIR extracts compact, similarity-preserving signatures using either classical computer vision descriptors or convolutional neural networks, and supports ten distance metrics for comparing feature embeddings. Although originally designed for scientific imagery within and beyond the visible spectrum, such as X-ray scattering patterns, micro-CT scans, and cell microscopy, its domain-agnostic design makes it well suited to remote sensing collections. In this work, image signatures were extracted with a ResNet50 backbone fine-tuned on UC Merced, and the $k=10$ nearest neighbors of each query were returned as candidate visual evidence. Each image was associated with its corresponding land-use class label, enabling evaluation of retrieval relevance and classification performance.

\section{Methods}
\subsection{Agentic visual RAG framework}

Fig.~\ref{fig:framework} illustrates the proposed Agentic Visual RAG framework for evidence-grounded land-use characterization. The framework extends conventional Visual RAG pipelines by introducing an iterative reasoning and verification process that evaluates the relationship between generated interpretations and visual evidence. In conventional RAG approaches, retrieved evidence is typically incorporated into the generation process as contextual input. However, the retrieved evidence does not necessarily establish that the resulting model-generated statements are supported by that information. 

To address this limitation, the proposed framework treats image retrieval and evidence verification as an interconnected process rather than two independent operations. The system first generates an initial interpretation of the input image, which is then decomposed into individual verifiable claims. These claims guide the selection and evaluation of retrieved visual evidence, allowing the framework to assess individual statements rather than solely relying on the overall cosine similarity between images. 

The framework consists of five stages: (1) initial visual interpretation, (2) geospatial claim extraction, (3) visual evidence retrieval, (4) claim-conditioned evidence selection, and (5) claim-level verification and iterative refinement. Unlike single-pass Visual RAG pipelines, the framework uses the verification step to determine whether additional claim generation and refinement are necessary. This creates a feedback loop where retrieved evidence can directly influence subsequent iterations, rather than being just used as supplementary context for initial generation. 

\begin{algorithm}[t]
\caption{Agentic Visual RAG}
\label{alg:agentic_vrag}
\begin{algorithmic}[1]
\Require Input remote sensing image $I$
\Ensure Evidence-grounded interpretation $H^*$
\State Retrieve top-$k$ visually similar gallery neighbors $E$
\State Majority-vote scene label $\hat{c}$ from neighbor folder names; let $\rho$ be its vote share
\State Generate initial interpretation $H_0$ with the VLM
      \Comment{if $\rho \ge 0.5$, condition prompts on $\hat{c}$ and inject a supported scene claim}
\State $H_t \leftarrow H_0$
\Repeat
    \State Extract claim set $C_t$ from $H_t$
    \State Rank evidence in $E$ for each claim with OpenCLIP (keep top~3 per claim)
    \State Label each claim supported, insufficient, or contradicted
    \State Keep supported claims
    \State Rewrite contradicted claims; keep a rewrite only when it is supported
    \State If insufficient claims remain, expand $E$ with additional neighbors and re-check
    \State $H_t \leftarrow$ the claims kept so far
\Until{every claim is supported or $T_{\max}$ reached}
\State $H^* \leftarrow H_t$
\State \Return $H^*$
\end{algorithmic}
\end{algorithm}

\subsection{Vision-language model and claim extraction}
Implemented through Ollama, our framework enables us to plug different VLMs to provide a quick switch among the vision-language backbones. 

This verify-and-revise loop can run four different backbones served locally through Ollama: \texttt{LLaVA-v1.6-Mistral-7B}, which integrates a CLIP ViT-L/14 vision encoder with a Mistral-7B-Instruct-v0.2 language model to perform multimodal reasoning, and three VLMs in the Qwen family: \texttt{Qwen3-VL-2B}, \texttt{Qwen3-VL-8B}, and \texttt{Qwen3-VL-8B-Thinking}~\cite{bai2025qwen3}. Prompts, fine-tuned ResNet retrieval, OpenCLIP evidence routing, and the iteration cap are held fixed, so differences across evaluation results reflect the backbone rather than the retrieval pipeline. 

For an input image $I$, the model generates an initial hypothesis $H_0$ describing relevant geospatial characteristics, including dominant land use, transportation infrastructure, vegetation, water bodies, and built environments. A structured prompting strategy is then used to decompose $H_0$ into atomic claims:

\begin{equation}
C = \{c_1,c_2,\ldots,c_n\},
\end{equation}

where each claim represents an independently verifiable observation.

The decomposition of generated interpretations into atomic claims is an important component of the proposed framework. Conventional image captioning or visual question-answering approaches generally produce holistic natural-language descriptions. This makes it difficult to independently assess the evidential validity of individual statements. A single interpretation may contain several observations with varying correctness. For example, an image description may correctly identify an airplane and a taxiway while simultaneously introducing unsupported assumptions about its function or color. 

By representing each part of the interpretation as a one-line sentence, each claim can be independently evaluated against the query and retrieved reference images. Claims that are labeled as insufficient or unsupported will be re-generated, while supported claims are retained for the final response. This design conceptually relates to claim decomposition and verification approaches in natural language processing, where complex problems are separated into smaller propositions that can be assessed against available evidence. This approach prevents an otherwise accurate interpretation from being discarded simply because it contains one or more unsupported statements. It also allows the framework to evaluate the reliability of model-generated content without assuming that the initial interpretation is entirely correct. 

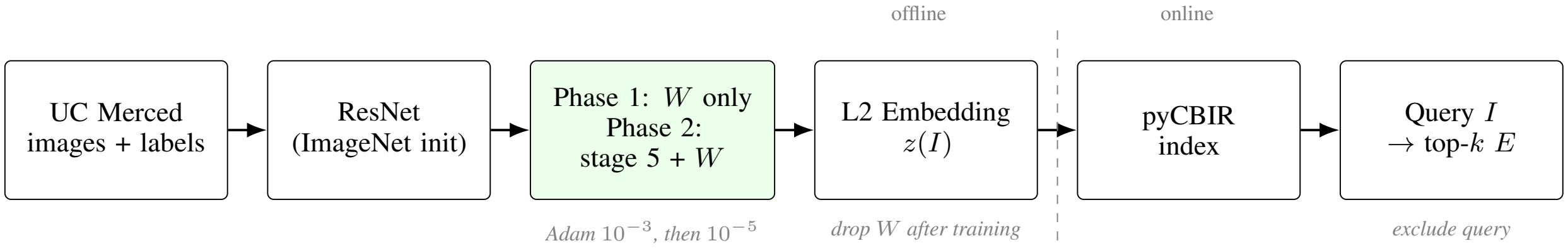
\begin{figure}[htbp]
\centering
\resizebox{\linewidth}{!}{
\begin{tikzpicture}[
  box/.style={draw, rounded corners=2pt, align=center, inner sep=6pt,
              minimum height=1.6cm, font=\small, text width=2.15cm},
  arr/.style={-{Latex}, thick},
  note/.style={font=\scriptsize\itshape, align=center, text=gray}
]

\node[box] (data) {UC Merced\\images + labels};
\node[box, right=0.45cm of data] (resnet) {ResNet\\(ImageNet init)};
\node[box, right=0.45cm of resnet, fill=green!8, text width=2.4cm] (ft)
  {Phase 1: $W$ only\\Phase 2: stage 5 + $W$};
\node[box, right=0.45cm of ft] (emb) {L2 Embedding\\$z(I)$};
\node[box, right=0.45cm of emb] (idx) {pyCBIR\\index};
\node[box, right=0.45cm of idx] (ret) {Query $I$\\$\to$ top-$k$ $E$};

\draw[arr] (data) -- (resnet);
\draw[arr] (resnet) -- (ft);
\draw[arr] (ft) -- (emb);
\draw[arr] (emb) -- (idx);
\draw[arr] (idx) -- (ret);

\node[note, below=0.12cm of ft] {Adam $10^{-3}$, then $10^{-5}$};
\node[note, below=0.12cm of emb] {drop $W$ after training};
\node[note, below=0.12cm of ret] {exclude query};

\coordinate (mid) at ($(emb.east)!0.5!(idx.west)$);
\draw[dashed, gray] ($(mid)+(0,1.15)$) -- ($(mid)+(0,-1.35)$);
\node[font=\scriptsize, gray] at ($(mid)+(-1.6,1.35)$) {offline};
\node[font=\scriptsize, gray] at ($(mid)+(1.5,1.35)$) {online};

\end{tikzpicture}
}
\caption{Offline fine-tuning and indexing pipeline for the ResNet retrieval
backend. Phase~1 trains the bias-free head $W$ with a frozen backbone
(Adam, initial learning rate $10^{-3}$);
phase~2 fine-tunes ResNet stage~5 and $W$
(Adam, initial learning rate $10^{-5}$).
The head is then discarded. The L2-normalized embeddings $z(I)$ are indexed
with pyCBIR and queried online to retrieve top-$k$ neighbors for claim verification.}
\label{fig:finetune_retrieval}
\end{figure}

\subsection{Content-based image retrieval (CBIR)}

Given an input image $I$, the CBIR module returns visually similar gallery images, which the VLM uses as external evidence during claim verification. Those neighbors come from an L2-normalized ResNet embedding $z(\cdot)$, trained as follows and indexed offline (Fig.~\ref{fig:finetune_retrieval}). 

To obtain domain-adapted embeddings, we fine-tune an ImageNet-pretrained ResNet50~\cite{he2016deep,deng2009imagenet} on UC Merced with a two-phase transfer-learning strategy. Notice that the 42 evaluation queries are held out of the training. Images are resized to $224\times 224$ and split with a stratified $85\%/15\%$ train/validation partition (seed~42). Training uses light augmentation (horizontal flip, brightness jitter of $\pm 0.1$, and contrast jitter in $[0.9,1.1]$). The network maps an image to the $2048$-dimensional global-average-pool vector $g_{\mathrm{GAP}}(I)$. During training, a dropout rate of $0.5$ is applied to that vector before the normalization below. After dropout, the final embedding and the bias-free softmax over the 21 land-use classes are 

\begin{equation}
z(I)=\frac{g_{\mathrm{GAP}}(I)}{\lVert g_{\mathrm{GAP}}(I)\rVert_2},
\qquad
p(y\mid I)=\mathrm{softmax}\!\big(W z(I)\big),
\label{eq:embedding}
\end{equation}

where $p(y\mid I)$ is the conditional probability that image $I$ belongs to class $y$, and $W$ is the weight matrix of the final classification layer, for $W\in\mathbb{R}^{21\times 2048}$ and with no bias. Each class score is the projection of the unit vector $z(I)$ onto a learned direction. The head is trained with categorical cross-entropy. In phase~1, the ResNet50 backbone is frozen and only $W$ is trained. In phase~2, ResNet stage~5 (\texttt{conv5}) is unfrozen and fine-tuned jointly with $W$. Both phases use Adam optimizer~\cite{kingma2014adam} for at most 12 epochs with batch size 32. The initial learning rates are $10^{-3}$ and $10^{-5}$. Training stops early if validation accuracy does not improve for 3 epochs, and the best weights are restored. The learning rate is halved when validation loss plateaus for 2 epochs, down to a floor of $10^{-6}$.

After training, $W$ is discarded and $z(I)$ is the retrieval embedding. Embeddings are computed for the full gallery, including the held-out queries, and indexed with pyCBIR. At query time, the same network embeds $I$, the query is removed from the gallery, and images are ranked by cosine similarity

\begin{equation}
s(I,I_i)=z(I)^{\top} z(I_i).
\label{eq:cosine}
\end{equation}

The module returns a set $E$ with the $k$ images with the top scores $s_i$, as in Eq.~\ref{eq:topk}.

\begin{equation}
E=\{(I_1,s_1),(I_2,s_2),\ldots,(I_k,s_k)\}.
\label{eq:topk}
\end{equation}

These neighbors serve two roles: they are the evidence for claim verification, and they provide a class prior. The majority class $\hat{c}$ of the neighbors' gallery folder names and its vote share $\rho$ are computed before the initial interpretation. If $\rho \ge 0.5$, $\hat{c}$ is written into the observation and claim prompts that produce $H_0$, together with the statement that the most similar gallery images carry this label, an instruction to keep that characterization unless the query image clearly conflicts, and a requirement that at least one claim name $\hat{c}$ and no other class. A scene claim stating $\hat{c}$ is then inserted as supported and is not verified, because checking it against the same neighbors would be circular. If $\rho < 0.5$, $H_0$ is generated without a class name, and $\hat{c}$ is added after the loop only if no kept claim states a class. The query's own label is never provided, and the query is excluded from the gallery.

To investigate the effect of feature representation on retrieval performance, we evaluated this embedding with two baselines that use the same cosine ranking and the same query exclusion. These include: (1) LeNet-based features~\cite{lecun1998gradient} from a pyCBIR network trained on the gallery, (2) features extracted from pretrained deep learning models (e.g., ImageNet-pretrained ResNet~\cite{he2016deep,deng2009imagenet}). The comparison between feature extraction approaches provides insight into whether learned deep visual representations improve the retrieval of relevant geospatial reference imagery compared with conventional image descriptors. Our retrieval quality findings for the three embeddings are reported in Table~\ref{tab:retrieval_results} and Fig.~\ref{fig:retrieval_comparison}.

\begin{table}[hb]
\centering
\caption{Criteria used for claim-level task accuracy.}
\label{tab:task_criteria}
\renewcommand{\arraystretch}{1.2}
\small

\begin{tabular}{>{\raggedright\arraybackslash}p{0.12\linewidth}
                p{0.5\linewidth} 
                p{0.15\linewidth} 
                p{0.08\linewidth}}
\hline\hline
\textbf{Label} & \textbf{Example claim} & \textbf{Predicted Label} & \textbf{Correct} \\
\hline

baseballdiamond & ``The image depicts an outdoor baseball field with a well-maintained infield.'' & baseballdiamond &
True \\

freeway & ``The image depicts a scene on an interstate highway.'' & freeway & True \\

chaparral & ``This is an image of a desert landscape with cacti.'' & desert & False \\

baseballdiamond & ``The image is an open field with a mound that might be a sand pit.'' & openfield & False \\

\hline\hline
\end{tabular}
\end{table}

\subsection{Claim verification}
Prior to claim verification, we apply claim-conditioned evidence routing with OpenCLIP (ViT-B/32)~\cite{cherti2023reproducible}. For each claim, images in the retrieved pool are scored by image-text similarity, and the top three candidates are retained. The VLM subsequently evaluates the claim with respect to the query image and this selected evidence subset, producing one of three verification outcomes:

\begin{equation}
v_i = f_{\mathrm{VLM}}(c_i, I, E_i), \qquad
v_i \in \{\text{supported},\ \text{insufficient},\ \text{contradicted}\},
\end{equation}

where $E_i$ is the OpenCLIP-selected set of three neighbor images for claim $c_i$. The class name is not part of the verification prompt. The scene claim that names the majority class is inserted as supported and is not verified. Claims classified as insufficient or contradicted initiate an additional refinement cycle. The class name and the list of gallery class names are provided in the final-response prompt when a kept claim states the class.

\begin{table}[t]
\centering
\renewcommand{\arraystretch}{1.4}
\caption{Computational components used in the proposed Agentic Visual RAG framework.}
\label{tab:tech_stack}
\begin{tabular}{%
  >{\raggedright\arraybackslash}p{0.28\linewidth}
  >{\raggedright\arraybackslash}p{0.62\linewidth}}
\hline\hline
\textbf{Component} & \textbf{Role in Framework} \\
\hline

Python &
Runs the agent loop, retrieval, verification, and evaluation. \\

Ollama &
Serves LLaVA and three Qwen3-VL models locally through its native chat API at \texttt{localhost:11434}. \\

LLaVA-v1.6-Mistral-7B and Qwen3-VL &
VLMs used for geospatial image initial interpretation, claim generation, claim verification, and final response.\\

ResNet50 (TensorFlow) &
Fine-tunes an ImageNet ResNet50 on UC Merced and produces the $2048$-dimensional L2-normalized embeddings indexed for retrieval. \\

pyCBIR &
The CBIR framework used to retrieve visually similar images as contextual evidence during verification. \\

OpenCLIP ViT-B/32 &
Image-text similarity model used for claim-conditioned evidence routing by selecting the top three relevant images from the retrieved evidence pool. \\

Streamlit &
Local interactive interface used to demonstrate the end-to-end Agentic Visual RAG workflow, including image upload, retrieval visualization, claim verification, and final interpretation. \\

\hline\hline
\end{tabular}
\end{table}

\subsection{Implementation and evaluation}

The framework was implemented in Python using Ollama (LLaVA-v1.6-Mistral-7B and three Qwen3-VL backbones) for vision-language inference, pyCBIR for image retrieval, and OpenCLIP ViT-B/32 for claim-conditioned evidence selection. The retrieval database consisted of indexed remote sensing images with associated class labels. Consistent prompts and retrieval parameters were used across experiments.

For content-based retrieval, we retrieve the top-$k{=}10$ neighbors under Eq.~\eqref{eq:cosine} and allow up to $T_{\max}{=}5$ verification--refinement iterations. OpenCLIP retains the top three claim-conditioned evidence images from this retrieved pool, as described above.

We evaluate on the UC Merced Land Use Dataset using two baselines: (i)~direct VLM inference without retrieval or claim verification, and (ii)~an agentic ablation without image retrieval, where the same claim verification and refinement loop operates on the query image only (no pyCBIR neighbors).

Task-accuracy and claim-level hallucination labels were assigned by human review of each system's final response and final claims. The gold class is the UC Merced folder label of the query image, and the predicted label is the land-use class implied by that response. We provide examples of our task accuracy criteria in Table~\ref{tab:task_criteria}. A response is marked correct when the predicted label is the gold class or a clear paraphrase of it, and incorrect when it names a different class or is too vague to assign one. The first row is accepted because it directly names ``baseball field'' within the claim. In the second row, ``interstate highway'' is accepted as a paraphrase of freeway. The third row is incorrect because desert is a different class from chaparral. The fourth row is incorrect because it describes a field and a mound without identifying a baseball diamond.

Table~\ref{tab:hallucination_criteria} highlights examples of criteria used for claim-level hallucination annotation. Annotators judged each final claim against the query image: a claim was labeled hallucinated if it asserted an object, attribute, count, spatial relationship, or contextual fact that was not directly observable or reasonably inferred from the query pixels. Reasonable scene-level inferences (e.g., identifying an airport from visible runways and aircraft) were not considered hallucinations when adequately supported by the query. For Agentic Visual RAG, the VLM verifier's \texttt{supported}/\texttt{insufficient}/\texttt{contradicted} label was not referenced; a claim marked \texttt{supported} in the loop could still be annotated as hallucinated if it did not match the query. The verification labels are solely for the keep/rewrite loop at inference time; hallucination annotation is an independent human judgment of the final claims and does not reuse those labels as ground truth.

\begin{table}[hb]
\centering
\caption{Criteria used for claim-level hallucination annotation.}
\label{tab:hallucination_criteria}
\renewcommand{\arraystretch}{1.2}
\small

\begin{tabular}{>{\raggedright\arraybackslash}p{0.32\linewidth} 
                p{0.18\linewidth} 
                p{0.42\linewidth}}
\hline\hline
\textbf{Example claim} & \textbf{Hallucinated} & \textbf{Reason} \\
\hline

``The image contains a runway.'' &
False &
A runway is clearly visible in the query image. \\

``There are approximately 20 parked aircraft.'' &
True &
Aircraft are not visible in the image. \\

``This is likely an airport.'' &
False &
Reasonable interpretation supported by visible runway and surrounding infrastructure. \\

``The scene is located in California.'' &
True &
Geographic location cannot be determined from the available visual evidence. \\

\hline\hline
\end{tabular}

\end{table}

\section{Results}
The Agentic Visual RAG framework rests on two assumptions: that the retrieval engine returns visually and semantically relevant neighbors, and that grounding VLM claims in this retrieved evidence improves interpretation beyond what the VLM achieves alone. We therefore report two complementary evaluations, each targeting one of these assumptions. 

First, we assess content-based retrieval quality under three feature extractors, since the evidence available to the agent can only be as good as the neighbors pyCBIR returns (Table~\ref{tab:retrieval_results} and Fig.~\ref{fig:retrieval_comparison}). Second, we evaluate end-to-end land-use interpretation quality for three configurations: direct VLM inference, an agentic ablation without image retrieval, and the full Agentic Visual RAG system (Tables~\ref{tab:vlm_comparison}-~\ref{tab:model_cost} and Fig.~\ref{fig:streamlit_workflow}). 

Comparing these configurations isolates the contribution of the agentic loop from that of retrieved visual evidence. Interpretation metrics were obtained on a frozen stratified split of 42~queries (two images per UC Merced class; seed~42), which guarantees that every land-use category is represented. Because each output required manual review of its claims and supporting evidence, a time-intensive process, we limited the human evaluation to this stratified subset.

\subsection{Retrieval performance}

\begin{table}[t]
\centering
\small
\caption{Retrieval performance of different feature extraction methods on the UC Merced Land Use Dataset.}
\label{tab:retrieval_results}
\renewcommand{\arraystretch}{1.2}

\begin{tabular}{lccc}
\hline\hline
\textbf{Metric} & \textbf{LeNet} & \textbf{Frozen ResNet} & \textbf{Fine-tuned ResNet} \\
\hline

\textbf{mAP} & 0.497 & 0.922 & \textcolor{OutputGreen}{\textbf{0.952}} \\
\textbf{P@5} & 0.381 & 0.881 & \textcolor{OutputGreen}{\textbf{0.929}} \\
\textbf{P@10} & 0.360 & 0.826 & \textcolor{OutputGreen}{\textbf{0.888}} \\

\hline
Agricultural & 0.953 & 1.0 & 1.0 \\
Airplane & 0.573 & 1.0 & 1.0 \\
Baseball Diamond & 0.426 & 1.0 & 1.0 \\
Beach & 0.932 & 1.0 & 1.0 \\
Buildings & 0.470 & 0.690 & 0.792 \\
Chaparral & 1.0 & 0.974 & 0.988 \\
Dense Residential & 0.169 & 0.863 & 0.858 \\
Forest & 0.794 & 1.0 & 1.0 \\
Freeway & 0.429 & 0.953 & 1.0 \\
Golf Course & 0.532 & 0.894 & 0.988 \\
Harbor & 0.939 & 1.0 & 1.0 \\
Intersection & 0.000 & 0.901 & 1.0 \\
Medium Residential & 0.071 & 0.860 & 0.778 \\
Mobile Home Park & 0.098 & 1.0 & 1.0 \\
Overpass & 0.100 & 0.895 & 1.0 \\
Parking Lot & 0.501 & 1.0 & 1.0 \\
River & 0.687 & 0.971 & 0.854 \\
Runway & 0.583 & 1.0 & 1.0 \\
Sparse Residential & 0.500 & 0.820 & 1.0 \\
Storage Tanks & 0.403 & 0.723 & 0.872 \\
Tennis Court & 0.271 & 0.812 & 0.860 \\

\hline\hline
\end{tabular}
\end{table}

Table~\ref{tab:retrieval_results} compares LeNet features, frozen ImageNet ResNet embeddings, and ResNet embeddings fine-tuned on UC Merced. Retrieval performance is evaluated using mean Average Precision (mAP), which measures the overall ranking quality across all retrieved images, Precision@5 (P@5), which is the proportion of relevant images among the top five retrieved results, and Precision@10 (P@10), which measures the proportion of relevant images within the top ten retrieved results.

Fine-tuned ResNet retrieval outperforms both alternatives, reaching mAP~$0.952$, P@5~$0.929$, and P@10~$0.888$. Frozen ResNet already provides strong neighborhood quality (mAP~$0.922$), whereas LeNet remains far weaker (mAP~$0.497$) and fails on several structurally similar built classes (e.g., intersection, medium residential, mobile home park, and dense residential). Per-class average precision for the fine-tuned model performs well for most scenes, with residual difficulty mainly on buildings, dense/medium residential, and rivers. Based on these results, fine-tuned ResNet retrieval was used as the default evidence backend for Agentic Visual RAG.

\begin{figure}[t]
    \centering
    \begin{subfigure}{\textwidth}
        \centering
        \includegraphics[width=0.6\linewidth]{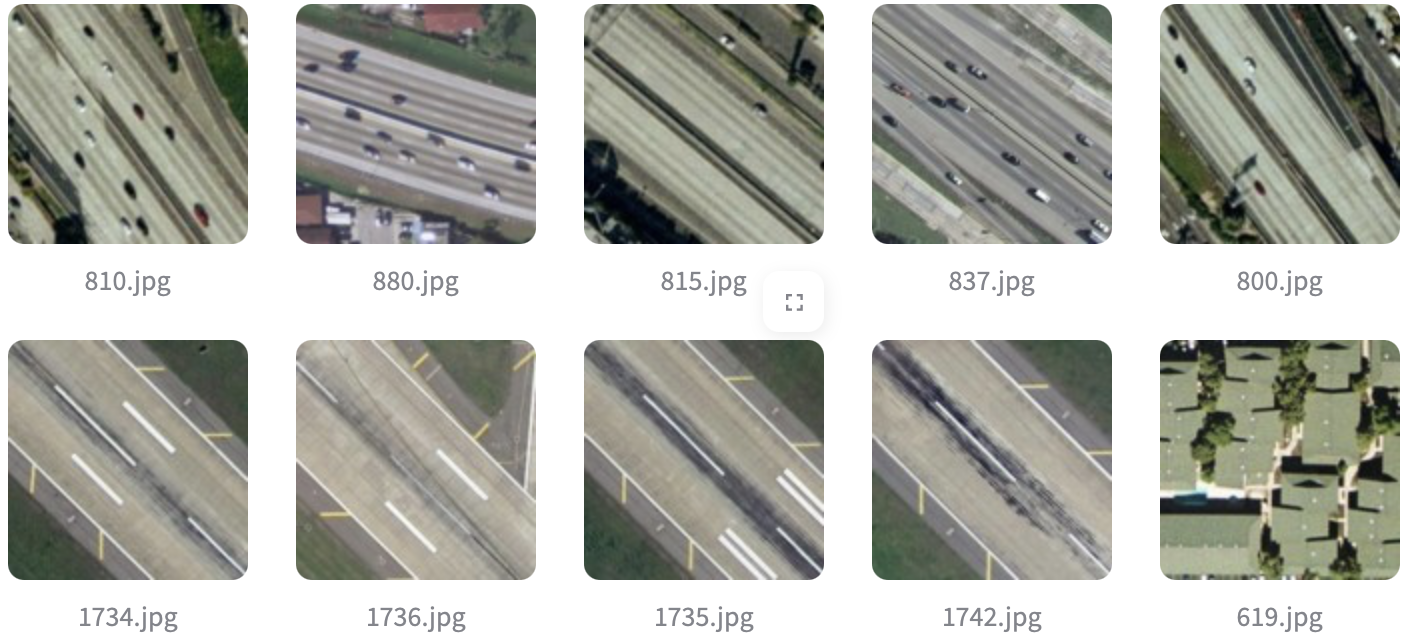}
        \caption{LeNet}
    \end{subfigure}

    \vspace{0.1cm}
    
    \begin{subfigure}{\textwidth}
        \centering
        \includegraphics[width=0.6\linewidth]{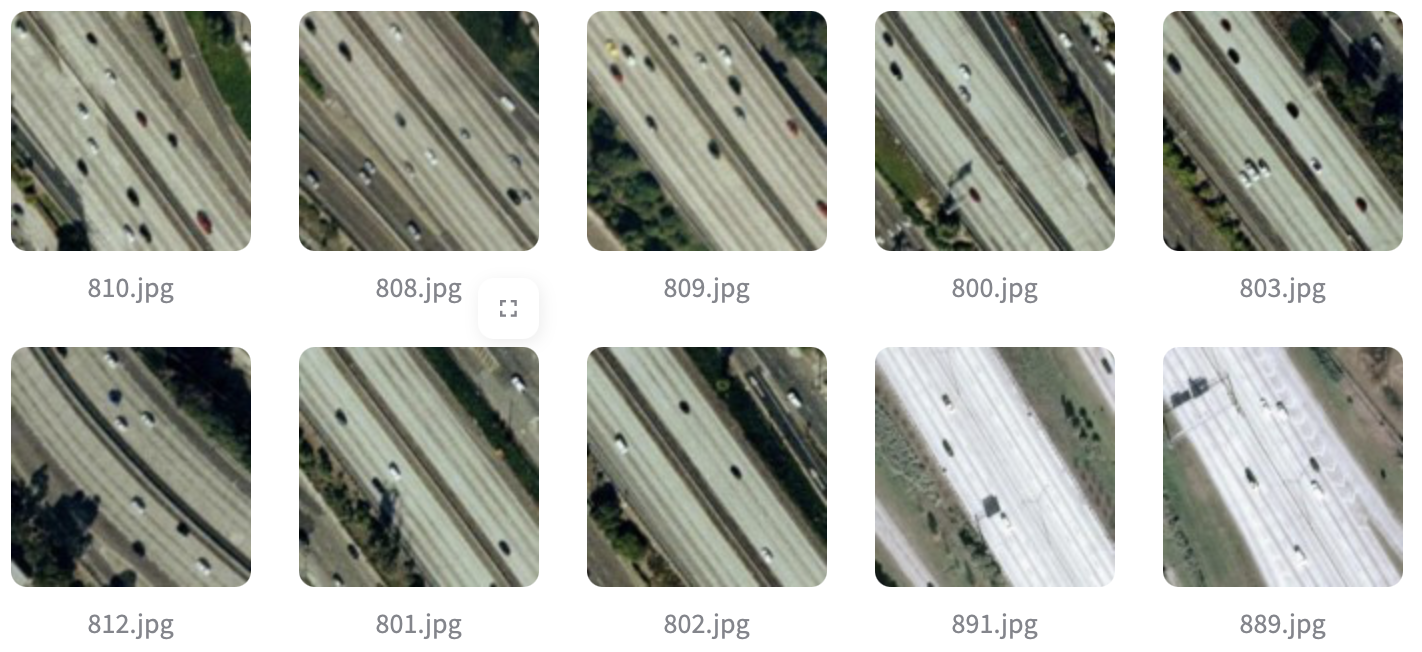}
        \caption{Frozen ResNet}
    \end{subfigure}

    \vspace{0.1cm}
    
    \begin{subfigure}{\textwidth}
        \centering
        \includegraphics[width=0.6\linewidth]{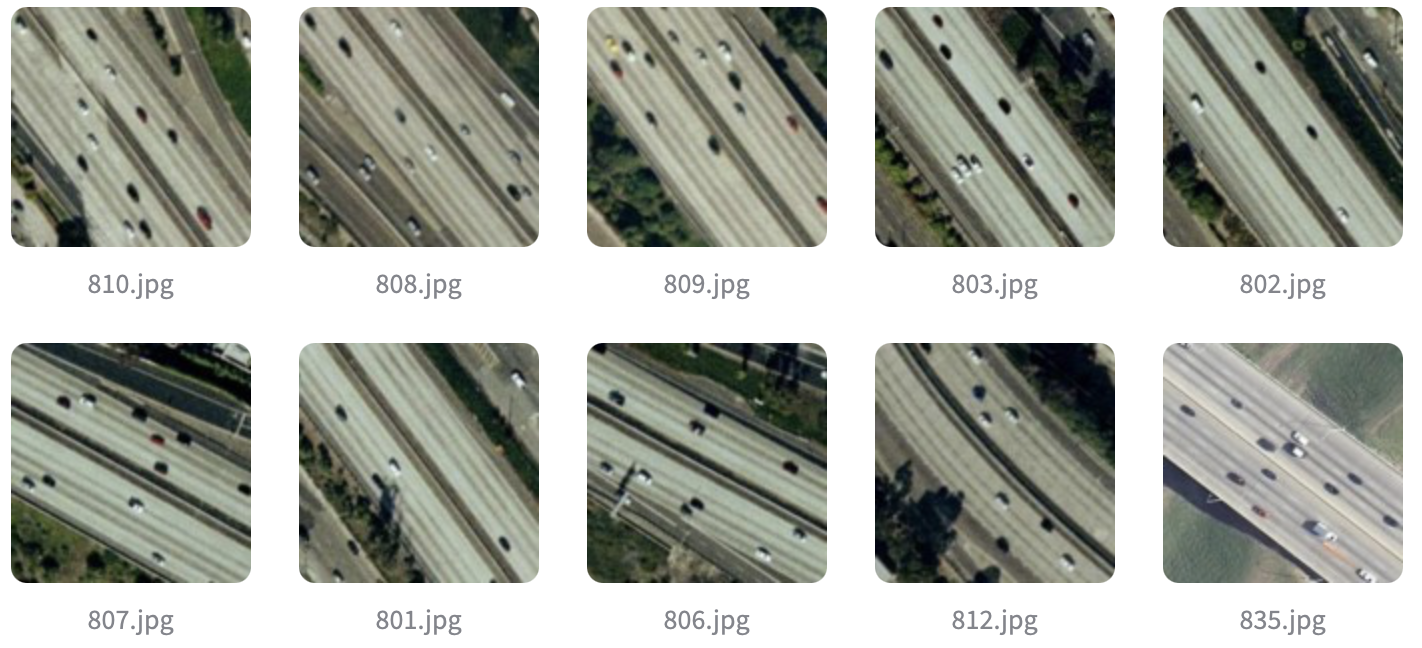}
        \caption{Fine-tuned ResNet}
    \end{subfigure}

    \caption{Comparison of retrieval results produced by LeNet, Frozen ResNet, and Fine-tuned ResNet.}
    \label{fig:retrieval_comparison}
\end{figure}

The qualitative differences between LeNet, Frozen ResNet, and Fine-tuned ResNet are also evident from the retrieved images shown in Fig.~\ref{fig:retrieval_comparison}. All three panels retrieve neighbors for the same freeway query, 810.jpg. LeNet correctly retrieves freeway images for the first five neighbors, and many of the remaining neighbors belong to the runway class. Frozen ResNet improves retrieval by returning all freeway images, though the last two are freeways of a lighter shade than the query. The fine-tuned ResNet also returns all freeway images, and those neighbors are closer to the query in appearance. On this example, domain-specific fine-tuning separates freeway from the visually similar runway class and keeps neighbors that match the query more closely.

\subsection{Land-use interpretation performance}

We evaluate each run with four metrics. Task accuracy refers to the fraction of queries for which the system's final response correctly identifies the ground-truth land-use class. Hallucination ratio is the fraction of final claims annotated as hallucinated according to the claim-level hallucination criteria shown in Table~\ref{tab:hallucination_criteria}. Hallucinations per query and claims per query are reported as complementary summary statistics. 

Table~\ref{tab:vlm_comparison} summarizes task accuracy and hallucination metrics across four backbones: LLaVA-v1.6-Mistral-7B, Qwen3-VL-2B, Qwen3-VL-8B, Qwen3-VL-8B-Thinking. Prompts, fine-tuned ResNet retrieval ($k{=}10$), OpenCLIP evidence routing, the iteration cap ($T_{\max}{=}5$), the 42-query split, and the hallucination rubric are unchanged. Agentic Visual RAG raises task accuracy for every backbone. LLaVA-v1.6-Mistral-7B improves from $69.05\%$ to $92.86\%$. The three Qwen3-VL models start lower under direct inference ($38.10\%$--$57.14\%$) and reach $90.48\%$--$92.86\%$ with retrieved neighbors. Per-class results for each backbone are reported in Appendix~\ref{app:per_class} (Tables~\ref{tab:per_class_llava}--\ref{tab:per_class_qwen8b_thinking}).

These accuracy gains should not be attributed to claim verification. In Agentic Visual RAG, the top-$k$ neighbors are retrieved before the initial interpretation, and their majority class is written into the prompts that produce $H_0$. At least one claim must spell the class label or a synonym, and the scene claim that states it is marked supported without verification. Neither baseline receives this neighbor vote. In the 42-image split, the majority class held at least half of the $k$ neighbors for every query ($\rho \ge 0.5$), and a $k$-nearest-neighbor vote on the same embedding alone is correct on 39 of 42 queries ($92.86\%$, $k{=}10$). Agentic Visual RAG matches this precision with LLaVA-v1.6-Mistral-7B and Qwen3-VL-2B ($92.86\%$), while Qwen3-VL-8B and Qwen3-VL-8B-Thinking reach $90.48\%$, one image fewer. On those extra misses the CBIR vote was correct, but the VLM rewrote or ignored the class in its final response. The vote therefore acts on $H_0$ as a soft prior rather than a fixed label, which is why Agentic Visual RAG can fall short of pure $k$-NN accuracy. Beyond these overrides, the remaining errors in all four backbones fall on visually similar classes, dense residential, medium residential, and buildings, where every backbone scores 0.5 under Agentic Visual RAG (Appendix~\ref{app:per_class}). The near-ceiling accuracy from 2B to 8B-Thinking is consistent with retrieval supplying most of the label signal.

Agentic ablation without gallery retrieval consistently performs below the full system for every backbone. Task precision falls below direct inference for LLaVA-v1.6-Mistral-7B ($45.24\%$) and Qwen3-VL-8B-Thinking ($38.10\%$), and increases only to $42.86\%$ and $59.52\%$ for Qwen3-VL-2B and Qwen3-VL-8B. Because this ablation removes both the class label and the neighbor images used in verification, it does not separate their effects. 

The hallucination ratio and hallucinations per query move differently under Agentic Visual RAG. Hallucinations per query fall for every backbone, but the ratio does not: it falls for Qwen3-VL-2B, from $25.24\%$ to $19.67\%$, and for Qwen3-VL-8B-Thinking, from $22.49\%$ to $18.75\%$. However, the ratio rises for LLaVA-v1.6-Mistral-7B, from $21.90\%$ to $28.85\%$, and for Qwen3-VL-8B, from $16.67\%$ to $23.26\%$. For those two backbones, the hallucination ratio rises even though hallucinations per query fall (from $1.10$ to $1.07$ and from $0.83$ to $0.71$). The loop keeps fewer claims per query ($3.71$ and $3.07$, versus $5.00$ under direct inference), so a higher fraction of the retained claims can be hallucinated even as hallucinations per query decline. Among the Agentic Visual RAG runs, the thinking model has the lowest ratio ($18.75\%$) and the fewest hallucinations per query ($0.57$, also the lowest in the table). Even after verification, $18.75\%$--$28.85\%$ of retained claims are hallucinated.

\begin{table}[t]
\centering
\caption{Land-use interpretation for four VLM backbones under direct inference, the agentic loop without image retrieval, and full Agentic Visual RAG. Green marks the best Agentic Visual RAG value in each metric.}
\label{tab:vlm_comparison}
\renewcommand{\arraystretch}{1.15}
\small

\begin{tabular}{llcccc}
\hline\hline
\textbf{Backbone} & \textbf{Setting} &
\makecell{\textbf{Task}\\\textbf{acc. (\%)}} &
\makecell{\textbf{Hallu.}\\\textbf{(\%)}} &
\makecell{\textbf{Hallu.}\\\textbf{/query}} &
\makecell{\textbf{Claims}\\\textbf{/query}} \\
\hline
LLaVA-v1.6-Mistral-7B & VLM-only              & 69.05 & 21.90 & 1.10 & 5.00 \\
           & Agentic (no retrieval)& 45.24 & 46.05 & 1.67 & 3.62 \\
           & Agentic Visual RAG    & \textcolor{OutputGreen}{\textbf{92.86}} & 28.85 & 1.07 & 3.71 \\
\hline
Qwen3-VL-2B & VLM-only             & 38.10 & 25.24 & 1.26 & 5.00 \\
            & Agentic (no retrieval)& 42.86 & 24.26 & 0.98 & 4.02 \\
            & Agentic Visual RAG   & \textcolor{OutputGreen}{\textbf{92.86}} & 19.67 & 0.86 & 4.36 \\
\hline
Qwen3-VL-8B & VLM-only             & 57.14 & 16.67 & 0.83 & 5.00 \\
            & Agentic (no retrieval)& 59.52 & 38.93 & 1.21 & 3.12 \\
            & Agentic Visual RAG   & 90.48 & 23.26 & 0.71 & 3.07 \\
\hline
Qwen3-VL-8B-Thinking & VLM-only    & 47.62 & 22.49 & 1.12 & 4.98 \\
                     & Agentic (no retrieval)& 38.10 & 32.77 & 0.93 & 2.83 \\
                     & Agentic Visual RAG & 90.48 & \textcolor{OutputGreen}{\textbf{18.75}} & \textcolor{OutputGreen}{\textbf{0.57}} & 3.05 \\
\hline\hline
\end{tabular}
\end{table}

\subsection{Token limits and query latency}

The accuracy in Table~\ref{tab:vlm_comparison} leaves open what each backbone costs to run. Table~\ref{tab:model_cost} reports the token limits used in these runs and the time taken for each query. The context window is the maximum number of tokens one call can hold, covering the prompt, the encoded image, and the generated reply: 8192 for LLaVA-v1.6-Mistral-7B and 16384 for each Qwen3-VL model. The output cap is the maximum number of new tokens the model may write in that reply. The three instruct models are limited to 1000 new tokens on every call. Qwen3-VL-8B-Thinking uses the limit of the individual call, and the largest of those limits is 1200. Both token columns are the limits configured for the reported runs. The latency columns are measured. For each of the 42 queries, the evaluation recorded the wall-clock time of that query's full procedure: direct generation for VLM-only, the verify-and-revise loop on the query image alone when retrieval is omitted, and the same loop together with image retrieval for Agentic Visual RAG. Each latency entry is the median of those 42 times. The last column is the slowest Agentic Visual RAG query.

\begin{table}[b]
\centering
\caption{Token limits and measured per-query latency on the 42-image split.}
\label{tab:model_cost}
\renewcommand{\arraystretch}{1.15}
\small
\begin{tabular}{lcc ccc c}
\hline\hline
& & & \multicolumn{3}{c}{\textbf{Median latency (seconds per query)}} & \\
\cline{4-6}
\textbf{Model} &
\makecell{\textbf{Context window}\\\textbf{(tokens)}} &
\makecell{\textbf{Output cap}\\\textbf{(tokens)}} &
\textbf{VLM-only} &
\makecell{\textbf{Agentic}\\\textbf{(no retrieval)}} &
\makecell{\textbf{Agentic}\\\textbf{Visual RAG}} &
\makecell{\textbf{Longest query}\\\textbf{(seconds)}} \\
\hline
LLaVA-v1.6-Mistral-7B & 8192 & 1000 & 26 & 47 & 116 & 2619 \\
Qwen3-VL-2B           & 16384 & 1000 & 10 & 13 & 31 & 49 \\
Qwen3-VL-8B           & 16384 & 1000 & 29 & 46 & 107 & 272 \\
Qwen3-VL-8B-Thinking  & 16384 & $\leq$1200 & 117 & 211 & 534 & 1185 \\
\hline\hline
\end{tabular}
\end{table}

These measurements separate the accuracy result from the cost of obtaining it. The Qwen3-VL models share the same context window, and their output caps differ by at most 200 tokens, so the latency gap is not a larger token allowance. Qwen3-VL-2B under Agentic Visual RAG reaches $92.86\%$ task accuracy at a median of 31~s per query. Qwen3-VL-8B-Thinking reaches $90.48\%$ at a median of 534~s. One thinking query, \texttt{intersection/1113.jpg}, took 1185~s, and the mean for that model is 518~s. The thinking model still produces the lowest hallucination rate in Table~\ref{tab:vlm_comparison}, $0.57$ hallucinations per query compared to the $0.86$ for Qwen3-VL-2B. The full loop is the slowest setting for every backbone, and direct inference is the fastest, which is the time cost of repeated claim checks. Read with the accuracy table, the smaller instruct model collects the task-accuracy gain from retrieved neighbors at a much lower latency, and the extra minutes spent by the thinking model go with its lower hallucination rate.

\subsection{Representative workflow demonstration}

\begin{figure}[t]
    \centering
    \setlength{\fboxrule}{0.8pt}
    \setlength{\fboxsep}{3pt}
    \fcolorbox{bordergray}{white}{%
        \includegraphics[width=0.95\linewidth]{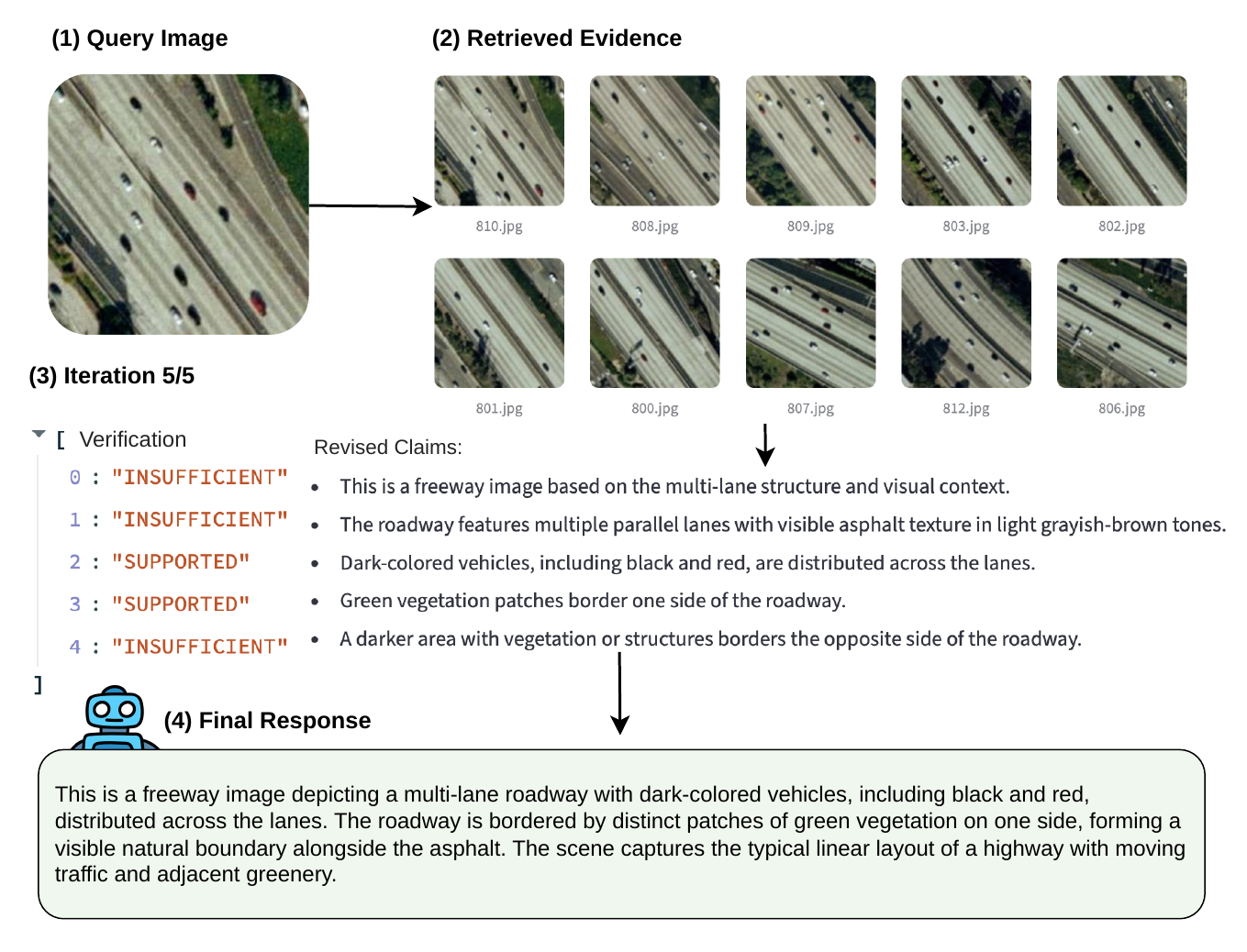}%
    }
    \caption{Representative Streamlit output for a freeway query. (1) user-provided query image, (2) retrieved visually similar images, (3) claim-level verification results, and (4) final evidence-grounded interpretation.}
    \label{fig:streamlit_workflow}
\end{figure}

To demonstrate the end-to-end functionality of the proposed Agentic Visual RAG framework, Fig.~\ref{fig:streamlit_workflow} shows a representative workflow assembled from outputs through the local Streamlit. The example illustrates how a user-provided remote sensing image is processed through initial interpretation, claim extraction, evidence retrieval, claim verification, and final response refinement.

 The workflow demonstrates how the framework integrates visual retrieval and iterative verification into the interpretation process. Panel (1) is the query image and panel (2) shows the retrieved gallery neighbors. Panel (3) assigns each extracted claim a verification label (\texttt{supported}, \texttt{insufficient}, or \texttt{contradicted}) at the final iteration. Panel (4) is the final interpretation after keeping only the supported claims, and adding the CBIR neighbor-vote class. In this freeway example, ``Dark-colored vehicles, including black and red, are distributed across the lanes,'' is marked as supported and is kept, while ``The roadway features multiple parallel lanes with visible asphalt texture in light grayish-brown tones'' is marked as insufficient and dropped.

\section{Discussion}
The experimental results separate the contributions of retrieval and claim verification. Task accuracy rises mainly because retrieved neighbors supply a class prior: a $k$-NN vote on the same embeddings reaches $92.86\%$, matching or exceeding Agentic Visual RAG, while the no-retrieval ablation stays far below. Verification still changes the textual output. Hallucinations per query fall for every backbone, and the hallucination ratio falls for Qwen3-VL-2B and Qwen3-VL-8B-Thinking, though it rises for LLaVA-v1.6-Mistral-7B and Qwen3-VL-8B even as per-query counts decline. Even after the loop, $18.75\%$--$28.85\%$ of retained claims remain hallucinated. Retrieval and verification are therefore complementary rather than interchangeable: neighbors drive the class label, and verification only partly filters the remaining claims. That dependence on neighbors makes retrieval quality central.

The comparison of retrieval models further illustrates the importance of evidence quality. Fine-tuning the ResNet retrieval model on remote sensing imagery produced highly discriminative embeddings that consistently retrieved semantically similar land-use scenes. Claim verification assumes well-matched neighbors; poorly matched references would provide ambiguous or misleading evidence.

The no-retrieval ablation isolates the role of external evidence. With the same verify-and-revise procedure but no gallery neighbors, task accuracy fell for LLaVA-v1.6-Mistral-7B ($69.05\%$ to $45.24\%$) and Qwen3-VL-8B-Thinking ($47.62\%$ to $38.10\%$), and rose by at most 4.8 points for Qwen3-VL-2B and Qwen3-VL-8B. The hallucination ratio rose for three of four backbones, by 10 to 24 points, and was essentially unchanged for Qwen3-VL-2B. This indicates that iterative self-verification alone does not reduce hallucinations when the model has no new evidence to check against. The cross-model results point the same way: without retrieval, backbones span $38.10\%$ to $59.52\%$ accuracy, but with retrieved neighbors, all four reach $90.48\%$ to $92.86\%$, and the 2B model comes within one image of the 8B-Thinking model. This indicates that retrieved evidence accounts for more of the accuracy than backbone scale in this setting, though we did not vary retrieval quality within the agentic loop, so this comparison does not test the effect of evidence quality.

Although this work focuses on land-use characterization, the proposed framework represents a more general approach to evidence-grounded visual reasoning. Many remote sensing tasks, such as disaster assessment, infrastructure monitoring, environmental change detection, and ecological analysis, require not only accurate predictions but also evidence that supports those predictions. The iterative retrieval-and-verification paradigm explored here may therefore provide a foundation for more transparent AI systems in a broader range of scientific imaging applications. 

\textbf{Limitations:} Several design choices limit what the results can show. The retrieval gallery and the query images come from the same dataset, and the retrieval embedding is fine-tuned on the same 21 classes. The 42 evaluation images are excluded from those weight updates, but the other images of each class remain both training examples and eligible neighbors. On the held-out queries this still produces strong same-class retrieval (mAP 0.952). The accuracy gains we report therefore combine two effects that this study does not separate: the benefit of receiving highly relevant reference images, and the benefit of claim-level verification and refinement. Our ablation removes retrieval and shows that the verification loop alone does not help. We also did not evaluate a single-pass Visual RAG setting or a loop restricted to one iteration. Consequently, more experiments are required to attribute the improvement to iterative verification specifically, and claims of outperforming single-step retrieval is to be verified.

The evaluation is also small and manually labeled. Results use 42 queries (two per class), a single seed, and lack confidence intervals, so differences of a few points correspond to one or two images. Per-class entries in Appendix~\ref{app:per_class} take only the values 0, 0.5, or 1 and should be read accordingly. Task accuracy and claim-level hallucination labels were assigned by human review under the criteria in Tables~\ref{tab:task_criteria} and \ref{tab:hallucination_criteria}, without a second annotator or an agreement statistic. The hallucination ratio depends on the number of claims retained, which falls when unsupported claims are filtered, so for Qwen3-VL-8B the ratio rose (16.67\% to 23.26\%) even as hallucinations per query fell (0.83 to 0.71, with 5.00 to 3.07 claims per query). UC Merced is a small, closed-set benchmark of 21 classes, and results may not transfer to noisier archives, other sensors, or open-ended queries. 

Also, experiments were limited to the UC Merced dataset, which contains relatively well-defined land-use categories. Additional evaluation on larger and more diverse remote sensing datasets is necessary to assess the generalization to more complex scenes, multiple imaging modalities, and temporally varying environments. Finally, the near-ceiling retrieval performance achieved on this benchmark may not translate directly to operational archives containing noisier or less homogeneous imagery. Future work should add the baselines above, evaluate retrieval from a gallery distinct from the query source, and use larger, independently annotated test sets.

\section{Conclusion}
We presented an Agentic Visual RAG framework for evidence-grounded land-use characterization that couples CBIR with iterative claim extraction, OpenCLIP-conditioned evidence routing, and VLM-based claim verification. In the UC Merced dataset, fine-tuned ResNet retrieval provides highly relevant neighbors, and Agentic Visual RAG improves task accuracy for all four backbones, with $92.86\%$ for LLaVA-v1.6-Mistral-7B and Qwen3-VL-2B and $90.48\%$ for Qwen3-VL-8B and Qwen3-VL-8B-Thinking. Hallucinations per query fall in every case. An ablation without image retrieval stays well below the full system, showing that the agentic loop requires retrieved visual evidence to realize these gains. Together, these results indicate that reliable geospatial VLMs should not only retrieve reference imagery, but also verify and refine claims against that evidence before answering. Future work will extend the framework beyond closed-set aerial scene characterization to broader scientific image analysis settings.

\section*{Acknowledgments}
This work was supported in part by the U.S. Department of Energy, Office of Science, Office of Workforce Development for Teachers and Scientists (WDTS) under the Science Undergraduate Laboratory Internship (SULI) program. This work was partially supported by the LBNL LDRD project ADTM as well as the projects ASCRIBE and CAMERA, maintained by the DOE ASCR under Contract No. DE-AC02-05CH11231.

\section*{Data and code availability}
The UC Merced Land Use Dataset~\cite{yang2010bag} is available at \texttt{https://vision.ucmerced.edu/datasets/}. Code will be available at
\texttt{https://github.com/dani-lbnl/raggedpycbir} upon clearing LBNL IPO.

\bibliographystyle{unsrt}  
\bibliography{references}  

@inproceedings{araujo2016searchable,
  author    = {Araujo, Flavio H. D. and Silva, Romuere R. V. and Medeiros, Fatima N. S. and Ushizima, Daniela M.},
  title     = {Searchable datasets in Python: images across domains, experiments, algorithms and learning},
  booktitle = {PyData San Francisco 2016},
  year      = {2016},
  month     = {August},
  address   = {San Francisco, CA},
  url       = {https://pydata.org}
}

@article{ARAUJO201913,
title = {Deep learning for cell image segmentation and ranking},
journal = {Computerized Medical Imaging and Graphics},
volume = {72},
pages = {13-21},
year = {2019},
issn = {0895-6111},
doi = {https://doi.org/10.1016/j.compmedimag.2019.01.003},
url = {https://www.sciencedirect.com/science/article/pii/S089561111830048X},
author = {Flávio H.D. Araújo and Romuere R.V. Silva and Daniela M. Ushizima and Mariana T. Rezende and Cláudia M. Carneiro and Andrea G. {Campos Bianchi} and Fátima N.S. Medeiros}
}

@article{liu2023visual,
  title={Visual instruction tuning},
  author={Liu, Haotian and Li, Chunyuan and Wu, Qingyang and Lee, Yong Jae},
  journal={Advances in neural information processing systems},
  volume={36},
  pages={34892--34916},
  year={2023}
}

@article{yao2022react,
  title={React: Synergizing reasoning and acting in language models},
  author={Yao, Shunyu and Zhao, Jeffrey and Yu, Dian and Du, Nan and Shafran, Izhak and Narasimhan, Karthik and Cao, Yuan},
  journal={arXiv preprint arXiv:2210.03629},
  year={2022}
}

@inproceedings{yang2010bag,
  title={Bag-of-visual-words and spatial extensions for land-use classification},
  author={Yang, Yi and Newsam, Shawn},
  booktitle={Proceedings of the 18th SIGSPATIAL international conference on advances in geographic information systems},
  pages={270--279},
  year={2010}
}

@inproceedings{cherti2023reproducible,
  title={Reproducible scaling laws for contrastive language-image learning},
  author={Cherti, Mehdi and Beaumont, Romain and Wightman, Ross and Wortsman, Mitchell and Ilharco, Gabriel and Gordon, Cade and Schuhmann, Christoph and Schmidt, Ludwig and Jitsev, Jenia},
  booktitle={Proceedings of the IEEE/CVF conference on computer vision and pattern recognition},
  pages={2818--2829},
  year={2023}
}

@article{lecun1998gradient,
  title={Gradient-based learning applied to document recognition},
  author={LeCun, Yann and Bottou, L{\'e}on and Bengio, Yoshua and Haffner, Patrick},
  journal={Proceedings of the IEEE},
  volume={86},
  number={11},
  pages={2278--2324},
  year={1998},
  publisher={Ieee}
}

@inproceedings{he2016deep,
  title={Deep residual learning for image recognition},
  author={He, Kaiming and Zhang, Xiangyu and Ren, Shaoqing and Sun, Jian},
  booktitle={Proceedings of the IEEE conference on computer vision and pattern recognition},
  pages={770--778},
  year={2016}
}

@inproceedings{deng2009imagenet,
  title={Imagenet: A large-scale hierarchical image database},
  author={Deng, Jia and Dong, Wei and Socher, Richard and Li, Li-Jia and Li, Kai and Fei-Fei, Li},
  booktitle={2009 IEEE conference on computer vision and pattern recognition},
  pages={248--255},
  year={2009},
  organization={Ieee}
}

@book{jensen2015intro,
  title={Introductory Digital Image Processing: A Remote Sensing Perspective},
  author={Jensen, John R.},
  year={2015},
  publisher={Pearson}
}

@article{zhu2017deep,
  title={Deep Learning in Remote Sensing: A Comprehensive Review and List of Resources},
  author={Zhu, Xiao Xiang and Tuia, Devis and Mou, Lichao and Xia, Gui-Song and Zhang, Liangpei and Xu, Feng and Fraundorfer, Friedrich},
  journal={IEEE Geoscience and Remote Sensing Magazine},
  volume={5},
  number={4},
  pages={8--36},
  year={2017},
  doi={10.1109/MGRS.2017.2762307}
}

@article{ma2019deep,
  title={Deep Learning in Remote Sensing Applications: A Meta-Analysis and Review},
  author={Ma, Lei and Liu, Yu and Zhang, Xueliang and Ye, Yuanxin and Yin, Gaofei and Johnson, Brian Alan},
  journal={ISPRS Journal of Photogrammetry and Remote Sensing},
  volume={152},
  pages={166--177},
  year={2019},
  doi={10.1016/j.isprsjprs.2019.04.015}
}

@article{liu2024remoteclip,
  title={RemoteCLIP: A Vision Language Foundation Model for Remote Sensing},
  author={Liu, Fan and Chen, Delong and Guan, Zhangqingyun and Zhou, Xiaocong and Zhu, Jiale and Ye, Qiaolin and Fu, Liyong and Zhou, Jun},
  journal={IEEE Transactions on Geoscience and Remote Sensing},
  volume={62},
  pages={1--16},
  year={2024},
  doi={10.1109/TGRS.2024.3390838}
}

@inproceedings{kuckreja2024geochat,
  title={GeoChat: Grounded Large Vision-Language Model for Remote Sensing},
  author={Kuckreja, Kartik and Danish, Muhammad Sohail and
          Naseer, Muzammal and Das, Abhijit and
          Khan, Salman and Khan, Fahad Shahbaz},
  booktitle={Proceedings of the IEEE/CVF Conference on Computer Vision and Pattern Recognition},
  pages={27831--27840},
  year={2024}
}

@inproceedings{liu2026skymoe,
  title={SkyMoE: A Vision-Language Foundation Model for Enhancing Geospatial Interpretation with Mixture of Experts},
  author={Liu, Jiaqi and Fu, Ronghao and Sun, Lang and
          Liu, Haoran and Yang, Xiao and Zhang, Weipeng and
          Na, Xu and Duan, Zhuoran and Yang, Bo},
  booktitle={Proceedings of the AAAI Conference on Artificial Intelligence},
  pages={7168--7178},
  year={2026}
}

@misc{liu2024surveyhallucination,
    title={A Survey on Hallucination in Large Vision-Language Models}, 
      author={Hanchao Liu and Wenyuan Xue and Yifei Chen and Dapeng Chen and Xiutian Zhao and Ke Wang and Liping Hou and Rongjun Li and Wei Peng},
      year={2024},
      eprint={2402.00253},
      archivePrefix={arXiv},
      primaryClass={cs.CV},
      url={https://arxiv.org/abs/2402.00253}, 
}

@article{bai2025qwen3,
  title={Qwen3-VL Technical Report},
  author={Bai, Shuai and Cai, Yuxuan and Chen, Ruizhe and Chen, Keqin and Chen, Xionghui and Cheng, Zesen and Deng, Lianghao and Ding, Wei and Gao, Chang and Ge, Chunjiang and Ge, Wenbin and Guo, Zhifang and Huang, Qidong and Huang, Jie and Huang, Fei and Hui, Binyuan and Jiang, Shutong and Li, Zhaohai and Li, Mingsheng and Li, Mei and Li, Kaixin and Lin, Zicheng and Lin, Junyang and Liu, Xuejing and Liu, Jiawei and Liu, Chenglong and Liu, Yang and Liu, Dayiheng and Liu, Shixuan and Lu, Dunjie and Luo, Ruilin and Lv, Chenxu and Men, Rui and Meng, Lingchen and Ren, Xuancheng and Ren, Xingzhang and Song, Sibo and Sun, Yuchong and Tang, Jun and Tu, Jianhong and Wan, Jianqiang and Wang, Peng and Wang, Pengfei and Wang, Qiuyue and Wang, Yuxuan and Xie, Tianbao and Xu, Yiheng and Xu, Haiyang and Xu, Jin and Yang, Zhibo and Yang, Mingkun and Yang, Jianxin and Yang, An and Yu, Bowen and Zhang, Fei and Zhang, Hang and Zhang, Xi and Zheng, Bo and Zhong, Humen and Zhou, Jingren and Zhou, Fan and Zhou, Jing and Zhu, Yuanzhi and Zhu, Ke},
  journal={arXiv preprint arXiv:2511.21631},
  year={2025},
  eprint={2511.21631},
  archivePrefix={arXiv},
  primaryClass={cs.CV},
  url={https://arxiv.org/abs/2511.21631}
}

@article{hacheme2025geovision,
  title   = {{GeoVision Labeler}: Zero-Shot Geospatial Classification with Vision and Language Models},
  author  = {Hacheme, Gilles Quentin and Tadesse, Girmaw Abebe and Robinson, Caleb and Zaytar, Akram and Dodhia, Rahul and Lavista Ferres, Juan M.},
  journal = {arXiv preprint arXiv:2505.24340},
  year    = {2025}
}

@article{datta2008image,
  title   = {Image Retrieval: Ideas, Influences, and Trends of the New Age},
  author  = {Datta, Ritendra and Joshi, Dhiraj and Li, Jia and Wang, James Z.},
  journal = {ACM Computing Surveys},
  volume  = {40},
  number  = {2},
  pages   = {1--60},
  year    = {2008}
}

@article{demir2016hashing,
  title   = {Hashing-Based Scalable Remote Sensing Image Search and Retrieval in Large Archives},
  author  = {Demir, Beg{\"u}m and Bruzzone, Lorenzo},
  journal = {IEEE Transactions on Geoscience and Remote Sensing},
  volume  = {54},
  number  = {2},
  pages   = {892--904},
  year    = {2016}
}

@article{wen2025rsrag,
  title   = {{RS-RAG}: Bridging Remote Sensing Imagery and Comprehensive Knowledge with a Multi-Modal Dataset and Retrieval-Augmented Generation Model},
  author  = {Wen, Congcong and Lin, Yiting and Qu, Xiaokang and Li, Nan and Liao, Yong and Lin, Hui and Li, Xiang},
  journal = {arXiv preprint arXiv:2504.04988},
  year    = {2025}
}

@article{zhang2024imagerag,
  title   = {Enhancing Ultra High Resolution Remote Sensing Imagery Analysis with {ImageRAG}},
  author  = {Zilun Zhang and Haozhan Shen and Tiancheng Zhao and Zian Guan and Bin Chen and Yuhao Wang and Xu Jia and Yuxiang Cai and Yongheng Shang and Jianwei Yin},
  journal = {arXiv preprint arXiv:2411.07688},
  year    = {2024},
  
}

@inproceedings{yu2025visrag,
  title     = {{VisRAG}: Vision-based Retrieval-Augmented Generation on Multi-modality Documents},
  author    = {Yu, Shi and Tang, Chaoyue and Xu, Bokai and Cui, Junbo and Ran, Junhao and Yan, Yukun and Liu, Zhenghao and Wang, Shuo and Han, Xu and Liu, Zhiyuan and Sun, Maosong},
  booktitle = {International Conference on Learning Representations},
  year      = {2025},
  url       = {https://openreview.net/forum?id=zG459X3Xge}
}

@inproceedings{lewis2020rag,
  title     = {Retrieval-Augmented Generation for Knowledge-Intensive {NLP} Tasks},
  author    = {Lewis, Patrick and Perez, Ethan and Piktus, Aleksandra and Petroni, Fabio and Karpukhin, Vladimir and Goyal, Naman and K{\"u}ttler, Heinrich and Lewis, Mike and Yih, Wen-tau and Rockt{\"a}schel, Tim and Riedel, Sebastian and Kiela, Douwe},
  booktitle = {Advances in Neural Information Processing Systems},
  volume    = {33},
  pages     = {9459--9474},
  year      = {2020}
}

@inproceedings{asai2024selfrag,
  title     = {{Self-RAG}: Learning to Retrieve, Generate, and Critique through Self-Reflection},
  author    = {Asai, Akari and Wu, Zeqiu and Wang, Yizhong and Sil, Avirup and Hajishirzi, Hannaneh},
  booktitle = {International Conference on Learning Representations},
  year      = {2024}
}

@article{yan2024crag,
  title   = {Corrective Retrieval Augmented Generation},
  author  = {Yan, Shi-Qi and Gu, Jia-Chen and Zhu, Yun and Ling, Zhen-Hua},
  journal = {arXiv preprint arXiv:2401.15884},
  year    = {2024}
}

@inproceedings{madaan2023selfrefine,
  title     = {{Self-Refine}: Iterative Refinement with Self-Feedback},
  author    = {Madaan, Aman and Tandon, Niket and Gupta, Prakhar and Hallinan, Skyler and Gao, Luyu and Wiegreffe, Sarah and Alon, Uri and Dziri, Nouha and Prabhumoye, Shrimai and Yang, Yiming and Gupta, Shashank and Majumder, Bodhisattwa Prasad and Hermann, Katherine and Welleck, Sean and Yazdanbakhsh, Amir and Clark, Peter},
  booktitle = {Advances in Neural Information Processing Systems},
  volume    = {36},
  year      = {2023}
}

@article{xu2024rsagent,
  title   = {{RS-Agent}: Automating Remote Sensing Tasks through Intelligent Agent},
  author  = {Xu, Wenjia and Yu, Zijian and Mu, Boyang and Wei, Zhiwei and Zhang, Yuanben and Li, Guangzuo and Peng, Mugen},
  journal = {arXiv preprint arXiv:2406.07089},
  year    = {2024}
}

@article{talemi2026agentic,
  title   = {Agentic {AI} in Remote Sensing: Foundations, Taxonomy, and Emerging Systems},
  author  = {Talemi, Niloufar Alipour and Boone, Julia and Afghah, Fatemeh},
  journal = {arXiv preprint arXiv:2601.01891},
  year    = {2026}
}

@article{ji2025mragsuite,
  title   = {{MRAG-Suite}: A Diagnostic Evaluation Platform for Visual Retrieval-Augmented Generation},
  author  = {Ji, Yuelyu},
  journal = {arXiv preprint arXiv:2509.24253},
  year    = {2025}
}

@inproceedings{min2023factscore,
  title     = {{FActScore}: Fine-grained Atomic Evaluation of Factual Precision in Long Form Text Generation},
  author    = {Min, Sewon and Krishna, Kalpesh and Lyu, Xinxi and Lewis, Mike and Yih, Wen-tau and Koh, Pang Wei and Iyyer, Mohit and Zettlemoyer, Luke and Hajishirzi, Hannaneh},
  booktitle = {Proceedings of the Conference on Empirical Methods in Natural Language Processing},
  year      = {2023}
}

@inproceedings{ru2024ragchecker,
  title     = {{RAGChecker}: A Fine-grained Framework for Diagnosing Retrieval-Augmented Generation},
  author    = {Ru, Dongyu and Qiu, Lin and Hu, Xiangkun and Zhang, Tianhang and Shi, Peng and Chang, Shuaichen and Jiayang, Cheng and Wang, Cunxiang and Sun, Shichao and Li, Huanyu and Zhang, Zizhao and Wang, Binjie and Jiang, Jiarong and He, Tong and Wang, Zhiguo and Liu, Pengfei and Zhang, Yue and Zhang, Zheng},
  booktitle = {Advances in Neural Information Processing Systems},
  volume    = {37},
  pages     = {21999--22027},
  year      = {2024},
  doi       = {10.52202/079017-0692}
}

@article{kingma2014adam,
  title={Adam: A method for stochastic optimization},
  author={Kingma, Diederik P and Ba, Jimmy},
  journal={arXiv preprint arXiv:1412.6980},
  year={2014}
}

@article{bai2023qwen,
  title={Qwen technical report},
  author={Bai, Jinze and Bai, Shuai and Chu, Yunfei and Cui, Zeyu and Dang, Kai and Deng, Xiaodong and Fan, Yang and Ge, Wenbin and Han, Yu and Huang, Fei and others},
  journal={arXiv preprint arXiv:2309.16609},
  year={2023}
}

@misc{ng2024reflection,
  author       = {Andrew Ng},
  title        = {Agentic Design Patterns Part 2: Reflection},
  howpublished = {The Batch, DeepLearning.AI},
  month        = mar,
  year         = {2024},
  url          = {https://www.deeplearning.ai/the-batch/agentic-design-patterns-part-2-reflection}
}

@misc{ng2024planning,
  author       = {Andrew Ng},
  title        = {Agentic Design Patterns Part 4: Planning},
  howpublished = {The Batch, DeepLearning.AI},
  month        = apr,
  year         = {2024},
  url          = {https://www.deeplearning.ai/the-batch/agentic-design-patterns-part-4-planning}
}

@inproceedings{singh2024agentic,
  author    = {Aditi Singh and Abul Ehtesham and Saket Kumar and Tala Talaei Khoei},
  title     = {Enhancing {AI} Systems with Agentic Workflows Patterns in Large Language Model},
  booktitle = {2024 IEEE World AI IoT Congress (AIIoT)},
  pages     = {527--532},
  year      = {2024},
  doi       = {10.1109/AIIoT61789.2024.10578990}
}

@misc{singh2025agenticrag,
  author        = {Aditi Singh and Abul Ehtesham and Saket Kumar and Tala Talaei Khoei and Athanasios V. Vasilakos},
  title         = {Agentic Retrieval-Augmented Generation: A Survey on Agentic {RAG}},
  year          = {2025},
  eprint        = {2501.09136},
  archivePrefix = {arXiv},
  primaryClass  = {cs.AI},
  url           = {https://arxiv.org/abs/2501.09136}
}

@misc{rao2026cave,
  author        = {Sneha Rao and Shaina Raza and Dhanesh Ramachandram},
  title         = {{CaVe-VLM-CoT}: An Interpretable Vision-Language Model Framework},
  year          = {2026},
  eprint        = {2606.18385},
  archivePrefix = {arXiv},
  primaryClass  = {cs.AI},
  url           = {https://arxiv.org/abs/2606.18385}
}

\newpage

\appendix
\renewcommand{\thesection}{Appendix \Alph{section}}

\begin{appendices}
\section{Per-class task accuracy}
\label{app:per_class}

Tables~\ref{tab:per_class_llava}--\ref{tab:per_class_qwen8b_thinking} report task accuracy for each UC Merced class on the 42-query split (two images per class, seed 42). An entry is the fraction of those two images whose final response matches the gold class under direct VLM inference, the agentic loop without image retrieval, and full Agentic Visual RAG.

\begin{table}[H]
\centering
\caption{Per-class task accuracy for LLaVA-v1.6-Mistral-7B. Each entry is the ratio of correctly answered queries to the two queries in that class.}
\label{tab:per_class_llava}
\renewcommand{\arraystretch}{1.15}
\small
\begin{tabular}{lccc}
\hline\hline
\textbf{Class} & \textbf{VLM-only} & \textbf{Agentic (no retrieval)} & \textbf{Agentic Visual RAG} \\
& \textbf{(ratio)} & \textbf{(ratio)} & \textbf{(ratio)} \\
\hline
Agricultural & 0.5 & 0.5 & 1.0 \\
Airplane & 1.0 & 1.0 & 1.0 \\
Baseball Diamond & 0.5 & 0.0 & 1.0 \\
Beach & 0.5 & 0.0 & 1.0 \\
Buildings & 1.0 & 1.0 & 0.5 \\
Chaparral & 0.0 & 0.5 & 1.0 \\
Dense Residential & 0.0 & 0.0 & 0.5 \\
Forest & 1.0 & 0.0 & 1.0 \\
Freeway & 1.0 & 0.5 & 1.0 \\
Golf Course & 0.5 & 1.0 & 1.0 \\
Harbor & 1.0 & 1.0 & 1.0 \\
Intersection & 1.0 & 1.0 & 1.0 \\
Medium Residential & 0.5 & 0.5 & 0.5 \\
Mobile Home Park & 0.0 & 0.5 & 1.0 \\
Overpass & 1.0 & 0.0 & 1.0 \\
Parking Lot & 1.0 & 1.0 & 1.0 \\
River & 1.0 & 0.5 & 1.0 \\
Runway & 1.0 & 0.5 & 1.0 \\
Sparse Residential & 0.5 & 0.0 & 1.0 \\
Storage Tanks & 1.0 & 0.0 & 1.0 \\
Tennis Court & 0.5 & 0.0 & 1.0 \\
\hline\hline
\end{tabular}
\end{table}

\begin{table}[H]
\centering
\caption{Per-class task accuracy for Qwen3-VL-2B. Each entry is the ratio of correctly answered queries to the two queries in that class.}
\label{tab:per_class_qwen2b}
\renewcommand{\arraystretch}{1.15}
\small
\begin{tabular}{lccc}
\hline\hline
\textbf{Class} & \textbf{VLM-only} & \textbf{Agentic (no retrieval)} & \textbf{Agentic Visual RAG} \\
& \textbf{(ratio)} & \textbf{(ratio)} & \textbf{(ratio)} \\
\hline
Agricultural & 0.0 & 0.0 & 1.0 \\
Airplane & 0.5 & 1.0 & 1.0 \\
Baseball Diamond & 0.5 & 1.0 & 1.0 \\
Beach & 0.5 & 0.0 & 1.0 \\
Buildings & 1.0 & 0.5 & 0.5 \\
Chaparral & 0.0 & 0.5 & 1.0 \\
Dense Residential & 0.0 & 0.0 & 0.5 \\
Forest & 0.5 & 0.5 & 1.0 \\
Freeway & 0.5 & 1.0 & 1.0 \\
Golf Course & 0.5 & 0.5 & 1.0 \\
Harbor & 1.0 & 1.0 & 1.0 \\
Intersection & 1.0 & 1.0 & 1.0 \\
Medium Residential & 0.0 & 0.0 & 0.5 \\
Mobile Home Park & 0.0 & 0.5 & 1.0 \\
Overpass & 0.5 & 0.0 & 1.0 \\
Parking Lot & 1.0 & 1.0 & 1.0 \\
River & 0.0 & 0.0 & 1.0 \\
Runway & 0.0 & 0.0 & 1.0 \\
Sparse Residential & 0.0 & 0.0 & 1.0 \\
Storage Tanks & 0.0 & 0.0 & 1.0 \\
Tennis Court & 0.5 & 0.5 & 1.0 \\
\hline\hline
\end{tabular}
\end{table}

\begin{table}[H]
\centering
\caption{Per-class task accuracy for Qwen3-VL-8B. Each entry is the ratio of correctly answered queries to the two queries in that class.}
\label{tab:per_class_qwen8b}
\renewcommand{\arraystretch}{1.15}
\small
\begin{tabular}{lccc}
\hline\hline
\textbf{Class} & \textbf{VLM-only} & \textbf{Agentic (no retrieval)} & \textbf{Agentic Visual RAG} \\
& \textbf{(ratio)} & \textbf{(ratio)} & \textbf{(ratio)} \\
\hline
Agricultural & 0.5 & 1.0 & 1.0 \\
Airplane & 0.5 & 1.0 & 1.0 \\
Baseball Diamond & 0.5 & 0.5 & 1.0 \\
Beach & 0.5 & 0.5 & 1.0 \\
Buildings & 0.5 & 1.0 & 0.5 \\
Chaparral & 0.5 & 0.5 & 0.5 \\
Dense Residential & 1.0 & 1.0 & 0.5 \\
Forest & 0.5 & 1.0 & 1.0 \\
Freeway & 1.0 & 1.0 & 1.0 \\
Golf Course & 0.0 & 0.0 & 1.0 \\
Harbor & 1.0 & 1.0 & 1.0 \\
Intersection & 1.0 & 1.0 & 1.0 \\
Medium Residential & 0.0 & 0.0 & 0.5 \\
Mobile Home Park & 0.5 & 0.5 & 1.0 \\
Overpass & 1.0 & 0.5 & 1.0 \\
Parking Lot & 1.0 & 1.0 & 1.0 \\
River & 1.0 & 0.5 & 1.0 \\
Runway & 0.0 & 0.0 & 1.0 \\
Sparse Residential & 0.0 & 0.0 & 1.0 \\
Storage Tanks & 0.5 & 0.0 & 1.0 \\
Tennis Court & 0.5 & 0.5 & 1.0 \\
\hline\hline
\end{tabular}
\end{table}

\begin{table}[H]
\centering
\caption{Per-class task accuracy for Qwen3-VL-8B-Thinking. Each entry is the ratio of correctly answered queries to the two queries in that class.}
\label{tab:per_class_qwen8b_thinking}
\renewcommand{\arraystretch}{1.15}
\small
\begin{tabular}{lccc}
\hline\hline
\textbf{Class} & \textbf{VLM-only} & \textbf{Agentic (no retrieval)} & \textbf{Agentic Visual RAG} \\
& \textbf{(ratio)} & \textbf{(ratio)} & \textbf{(ratio)} \\
\hline
Agricultural & 0.0 & 0.5 & 1.0 \\
Airplane & 1.0 & 0.5 & 1.0 \\
Baseball Diamond & 0.5 & 0.0 & 1.0 \\
Beach & 0.5 & 0.5 & 1.0 \\
Buildings & 1.0 & 0.0 & 0.5 \\
Chaparral & 1.0 & 1.0 & 0.5 \\
Dense Residential & 1.0 & 1.0 & 0.5 \\
Forest & 0.5 & 0.5 & 1.0 \\
Freeway & 0.5 & 0.5 & 1.0 \\
Golf Course & 0.0 & 0.0 & 1.0 \\
Harbor & 1.0 & 1.0 & 1.0 \\
Intersection & 0.5 & 0.0 & 1.0 \\
Medium Residential & 0.0 & 0.0 & 0.5 \\
Mobile Home Park & 0.0 & 0.0 & 1.0 \\
Overpass & 0.0 & 0.0 & 1.0 \\
Parking Lot & 1.0 & 1.0 & 1.0 \\
River & 1.0 & 1.0 & 1.0 \\
Runway & 0.0 & 0.0 & 1.0 \\
Sparse Residential & 0.0 & 0.0 & 1.0 \\
Storage Tanks & 0.0 & 0.0 & 1.0 \\
Tennis Court & 0.5 & 0.5 & 1.0 \\
\hline\hline
\end{tabular}
\end{table}

\end{appendices}

\end{document}